\documentclass[letterpaper]{article} 
\usepackage{aaai2027}  
\usepackage[hyphens]{url}  
\usepackage{graphicx} 
\usepackage{natbib}  
\usepackage{caption} 
\usepackage{newfloat}
\usepackage{listings}
\DeclareCaptionStyle{ruled}{labelfont=normalfont,labelsep=colon,strut=off} 
\usepackage{booktabs}
\usepackage{amsmath}
\graphicspath{{images/}}
\newcommand{\kprev}{\kappa_{\mathrm{prev}}}

\title{Learning When to Stop: A Convergence-Predictor Cascade with Cold-Start Exits\\
for Industrial Active Learning}
\author{
    Akshay Koul,
    Sugumar Murugesan,
    Xiaoyu Chu,
    Prithvi Sen
}
\affiliations{
    Amazon Selection and Catalog Systems, Amazon\\
    \{koulaks, musuguma, xiaoychu, prithsen\}@amazon.com
}

\begin{document}

\maketitle

\begin{abstract}
Industrial text-classification fleets are built and maintained through an active-learning
loop that solicits human labels until a stopping rule declares the model converged. The
deployed rule, a windowed entropy-stability rule, cannot fire until several labeling
iterations have elapsed, so every session pays a fixed labeling cost even when the model
is stable from the outset. We replace this rule with a learned per-iteration convergence
predictor, trained offline on logged sessions with hindsight pseudo-labels, combined with
a survival-style evidence accumulator and a plateau fallback. The resulting three-stage
cascade can stop at any iteration, including iteration 0, and is strictly additive: in
deployment it can only stop a session earlier than the existing rule, never later.
Evaluated retrospectively on 351 logged sessions, the cascade cuts per-session
human labeling effort by an expected 66\% while keeping both false-stop risk and
downstream-metric risk within tolerance, and it makes cold-start exits that no windowed
rule can make. In an incremental deployment in our classifier-authoring pipeline, covering more than 100 classifiers so far, the cascade has reduced labeling effort by 79\%.
\end{abstract}

\section{Introduction}

Large-scale product catalogs must be continuously curated to stay safe and compliant:
products are recalled, new regulations take effect, and sellers list new items every day.
Platforms therefore run fleets of text classifiers that flag policy-violating products,
each authored and periodically retrained through an active-learning loop that solicits
human labels until the classifier is judged converged. Deciding \emph{when} a session has
gathered enough labels is a stopping-time decision under uncertainty: stopping too late
wastes annotation and delays deployment, while stopping too early ships an unstable model
that makes enforcement errors, across thousands of concurrent sessions.

Today, this decision is made by a \emph{windowed entropy-stability rule}
(hereafter the \emph{windowed rule})---a standard trailing-window stability criterion of
the kind long studied in active learning \citep{vlachos2008stopping,settles2009}---which
monitors the average prediction entropy and cannot fire until that entropy has held flat
across at least five labeling iterations. This imposes a fixed label-burden floor on every
session: even when the labeled data is bootstrapped from upstream sources and the model is
already stable at the outset, the windowed rule prevents the session from stopping until
it has bought several more labeling iterations.

The waste is large. Sessions routinely keep soliciting labels well after all quality
criteria are met---hundreds of avoidable human labels each, with no change to the shipped
model. Moreover, 28\% of
sessions already meet the fleet's operational quality targets at iteration 0, before the
first human label is requested. These sessions are the largest saving
opportunity---publication with \emph{zero} new human labels, without ever onboarding an
annotator to the session---and the windowed rule structurally forbids them from exiting.

We contribute a supervised early-exit framework that replaces the windowed rule with a
learned, per-iteration convergence predictor. The central obstacle is that a correct early
exit has no observable ground truth: whether stopping at iteration $t$ would have been
safe is a counterfactual. We resolve it in hindsight: an iteration is labeled converged if
its model already reproduces the decisions of the model that was eventually published
under the windowed rule. Our contributions:
\begin{itemize}
  \item A supervised formulation of the stopping decision, with convergence pseudo-labels
        generated in hindsight from agreement with the published model.
  \item A three-stage stopping cascade with a tunable precision/effort operating point
        that can stop a session at any iteration---including iteration 0, publishing with
        zero \emph{new} human labels, which no windowed rule can do.
  \item An evaluation on a temporal holdout of logged sessions: the cascade early-stops 88\% of
        sessions within the risk tolerance (the rest fall back to the windowed rule, as
        today), cutting an expected 66\% of post-bootstrap human labels per session;
        post-publication human audits confirm preserved precision.
\item An incremental deployment in our classifier-authoring pipeline that has reduced labeling effort by 79\% across more than 100 classifiers.
\end{itemize}

\section{Background: The Active-Learning Training Loop}

A \emph{session} is one training run of one classifier (authored from scratch or
retrained), and it proceeds in \emph{iterations}. Iteration 0 is a warm start: a model is
trained on pre-existing supervision (labels bootstrapped from upstream systems) and its
prediction scores are obtained over the full corpus---every document in the classifier's
corpus is scored at every iteration. Each subsequent iteration acquires a batch of human
labels through active learning, retrains the model, and rescores the corpus.

A session stops and its model is \emph{published} when two conditions hold
simultaneously. First, the \emph{business gate} must pass: precision, recall,
and a minimum label count meet operational targets. (The warm-start labels typically
satisfy the minimum label count, so the business gate can pass at iteration 0.) Second,
the windowed rule must fire: the average entropy of the model's predictions over the
corpus must hold steady across the last $W$ iterations. The business gate is the primary
quality bar; the windowed rule confirms that the decision boundary has stopped shifting
with each new batch of labels. Published models remain subject to post-publication human
audit.

Consistent behavior across iterations is genuine evidence of stability, but as the sole
check the windowed rule has three weaknesses. (1) \emph{It is blind to prediction flips}:
a prediction can flip from one confident class to another without changing the model's
confidence, so the average entropy never moves. (2) \emph{It resets on noise}: a single
noisy iteration breaks the flat trend and restarts the wait. (3) \emph{It cannot fire
early}: the rule needs $W$ trailing iterations of history, so a session can never exit
before soliciting several batches of human labels, including the 28\% of sessions that
already pass the business gate at iteration 0. The third motivates our design; the
Results section quantifies the first two.

\section{Related Work}

Prior stopping criteria for active learning watch a stability signal over a trailing
window. Stabilizing Predictions \citep{bloodgood2009,bloodgood2013} stops when consecutive
models' predictions agree across the window; Predicted Change of F-measure
\citep{bloodgood2019} stops when the estimated change in F-measure is small;
confidence-based criteria \citep{vlachos2008stopping,zhu2010confidence} and generalization
bounds \citep{ishibashi2020stopping} provide further heuristics, catalogued by
\citet{settles2009}; our deployed rule is the entropy-monitoring member of this family.
All of them need $W$ trailing iterations of stable history, so they stop later than the
evidence warrants and never at iteration 0, and none learns from historical session
outcomes.

Active learning has also been cast as sequential decision-making: reinforcement learning
learns a labeling policy from simulated episodes \citep{fang2017rlal}, and cost-based
optimal stopping halts when marginal labeling cost exceeds expected benefit
\citep{pullarstrecker2024costoptimum}. Both need inputs an industrial fleet cannot supply,
such as observable reward or held-out performance estimates.

We take a third route: a supervised convergence predictor learned offline from logged
sessions, with hindsight labels and features available from iteration 0. It needs no
minimum number of iterations and no simulator or reward. We combine it with survival-style
evidence accumulation \citep{ibrahim2001survival} and a plateau fallback
\citep{satopaa2011kneedle}.

\section{Methodology}

We propose a three-stage \emph{stopping policy}---a cascade summarized in Algorithm 1
(Figure~\ref{fig:alg}). At every iteration $t$, including iteration 0, a
\emph{convergence predictor} estimates the probability $p_t$ that the session has
converged. Three stopping conditions consume this probability: (1) a static threshold,
(2) a survival-style evidence accumulator, and (3) a trailing-window plateau fallback.
Every stop is gated on the business gate, and in deployment the windowed rule is kept as
a fourth OR-condition.

\begin{figure}[t]
  \textbf{Prior: windowed rule}
\begin{lstlisting}[frame=single]
for t = 0, 1, 2, ...:
  retrain on labels; score corpus
  if business_gate passes and
     slope(entropy[t-W+1..t]) in [-e, +e]:
    stop and publish    # needs >= W iters
  acquire human labels
\end{lstlisting}
  \textbf{Proposed: learned convergence cascade}
\begin{lstlisting}[frame=single]
S <- 1
for t = 0, 1, 2, ...:
  retrain on labels; score corpus
  s_t <- features(state up to t)
  p_t <- predictor P(converged | s_t)
  S   <- S * (1 - p_t)  # evidence
  if business_gate passes and
     ( p_t >= tau             # (1) threshold
       or S <= alpha          # (2) survival
       or plateau(p or kappa_prev, W)  # (3)
       or windowed_rule(t) ): # (4) kept
    stop and publish    # can fire at t=0
  acquire human labels
\end{lstlisting}
  \caption{Algorithm 1: the prior windowed rule versus the proposed learned cascade,
  which exits on any gated condition, including at iteration 0. Condition (4) keeps the
  existing rule, so a session never runs longer than it does today.}
  \label{fig:alg}
\end{figure}

\subsection{Convergence Pseudo-Labels}

We label stop decisions in hindsight, using the published model as the reference.
Because every corpus document is scored at every iteration, we can compare the decisions
of the iteration-$t$ model with the decisions of the published model. If they already
agree, the labeling that happened after $t$ left the shipped behavior essentially
unchanged---iteration $t$ was, in hindsight, a safe place to stop. The reference is
trustworthy: we deliberately restrict training to audit-passing sessions, so all
published models in our training data passed post-publication human audit and agreement
with the published model is agreement with verified quality. These pseudo-labels mark \emph{stop decisions}; no document labels are
generated. The Limitations section discusses what this reference establishes.

Concretely, we measure how closely the iteration-$t$ model's decisions match the
published model's decisions over the scored corpus, using two scores. The \emph{observed
agreement} $o_t$ is the fraction of documents on which the two models make the same
decision. \emph{Cohen's kappa} \citep{cohen1960} corrects that fraction for agreement
expected by chance:
\begin{equation}
  \kappa_t = \frac{o_t - e_t}{1 - e_t},
  \label{eq:kappa}
\end{equation}
where $e_t$ is the agreement expected if the two models assigned labels independently at
random, each according to its own label distribution. The adopted pseudo-label is
\begin{equation}
  y_t =
  \begin{cases}
    1 & \text{if } \kappa_t \ge 0.90 \text{ and } o_t \ge 0.95 \\
      & \quad \text{and the business gate passes at } t, \\
    0 & \text{otherwise.}
  \end{cases}
  \label{eq:label}
\end{equation}
The agreement thresholds sit above the Landis--Koch ``almost perfect'' range
\citep{landis1977}; Appendix~\ref{app:labels} shows how results move with them and with
two alternative label definitions. Because pseudo-labels are computed from metrics the
pipeline already caches, they can be regenerated over the full history whenever
thresholds or business rules change, with no new data collection.

\subsection{The Convergence Predictor and Its Features}

At iteration $t$, the predictor estimates
\begin{equation}
  p_t := P(y_t = 1 \mid s_t),
  \label{eq:pred}
\end{equation}
where $y_t$ is the pseudo-label of Eq.~(\ref{eq:label}) and $s_t$ is a feature vector
describing the session state up to iteration $t$. The features fall into seven engineered
groups (full list in Appendix~\ref{app:features}): (1) \emph{agreement with the previous
iteration}, led by $\kprev$ (Cohen's kappa against the previous iteration's decisions)
and its per-class components; (2) \emph{prediction-distribution statistics};
(3) \emph{entropy quantiles}, the full uncertainty profile rather than its mean;
(4) \emph{threshold margins}, the distance of corpus scores to the decision thresholds,
which shrinks before a prediction flips; (5) \emph{confusion-matrix fractions} of the
model's predictions against the human labels; (6) \emph{normalized label counts}; and
(7) a few \emph{interaction terms}. Every feature uses only information available at or
before iteration $t$. At iteration 0, lag features such as $\kprev$ do not exist and are
passed as missing values, which the predictor handles natively, so it can score
iteration 0 without imputation---something no windowed rule can do.

\subsection{Model Training}

The predictor is a LightGBM classifier \citep{ke2017lightgbm} trained with weighted
binary cross-entropy (exact loss in Appendix~\ref{app:models}) on all training sessions.
Two weighting decisions matter. First, positive iterations are rare: a session spends
most of its iterations not yet converged, so only 12.5\% of training iterations satisfy
Eq.~(\ref{eq:label}), and the loss reweights the two classes by inverse frequency.
Second, sessions whose $\kappa_t$ eventually reaches high values give a cleaner
convergence signal than sessions that never agree well with their published model, so
the loss upweights them.

\subsection{The Stopping Cascade}

At inference time, three conditions consume the predictor output $p_t$; a session stops
at the first iteration where any condition fires and the business gate passes.

\emph{Stage 1: static threshold.} Stop when $p_t \ge \tau$. $\tau$ is tuned on validation
for high stop precision. Each iteration is judged independently, so gradually mounting
evidence is ignored.

\emph{Stage 2: survival accumulator.} To use mounting evidence, we treat $p_t$ as a
per-iteration stopping hazard \citep{ibrahim2001survival} and accumulate it into a
survival score
\begin{equation}
  S(t) = \prod_{i=0}^{t} (1 - p_i),
  \label{eq:surv}
\end{equation}
stopping at the first $t$ where $S(t) \le \alpha$. A run of moderately confident
iterations can drive $S(t)$ below $\alpha$ even when no single $p_t$ clears $\tau$, so
this stage stops earlier than Stage 1 on sessions whose confidence rises gradually.

\emph{Stage 3: plateau fallback.} For sessions where neither learned stage fires, stop if
$p_t$ or $\kprev$ has been flat over the last $W$ iterations \citep{satopaa2011kneedle}.
Stages 1 and 2 use the trained predictor; Stage 3 is a slope heuristic whose window and
threshold are tuned on our fleet.

\section{Experimental Setup}

\paragraph{Data.} All evaluations are retrospective: each stopping rule is replayed over
logged sessions, and no live session was affected. The predictor is trained on
earlier logged sessions; the test set is a strictly later temporal holdout of 351
business-passing sessions (2,731 iterations), so every evaluation is forward in time.
Business-passing sessions are those whose business gate passes before publication; no
rule can stop the others early. Every iteration-0 model is trained from its bootstrapped labels alone, so a
retraining is identical to a first-time authoring run.

\paragraph{Baselines.} We compare against (a) \emph{business-pass only}, which stops at
the first iteration the business gate passes; (b) two published stopping criteria,
Stabilizing Predictions \citep{bloodgood2009} and Predicted Change of F-measure
\citep{bloodgood2019}; (c) the windowed rule with a shortened window ($w{=}3$); and (d) a
static mean-entropy threshold that stops once the average prediction entropy over the
corpus falls below a fixed level. All rules, including the cascade,
are judged against the same 0.05 risk tolerance defined below, and Table~\ref{tab:main}
reports which stay within it. The current windowed rule ($w{=}5$) defines the publication point and is
the reference against which all savings are measured.

\paragraph{Training protocol.} We use five-fold cross-validation grouped by session
within the training window. The Stage-1 threshold $\tau$ is calibrated to at least 0.95
stop precision, giving the \emph{conservative} operating point; the survival level
$\alpha$ and the Stage-3 fallback are then selected to maximize coverage subject to the
risk tolerance below, giving the \emph{high-coverage} operating point used in the main
results. We report 95\% confidence intervals from session-level bootstrap resampling.

\paragraph{Evaluation metrics.} The primary evaluation is risk-based. \emph{False-Stop
Risk} (FSR) measures how far a stopped model falls short of the agreement bars of
Eq.~(\ref{eq:label}):
\begin{equation}
  \mathrm{FSR} = \operatorname{clip}\!\left(1 - \min\!\left(\tfrac{\kappa}{0.90},
  \tfrac{o}{0.95}\right),\, 0,\, 1\right),
  \label{eq:fsr}
\end{equation}
where $\kappa$ and $o$ are the agreement scores of Eq.~(\ref{eq:kappa}) at the stopped
iteration; we report the mean over stopped sessions. \emph{Downstream-Metric Risk} (DMR)
is the mean degradation of the business-gate metrics (such as the classifier's precision
and recall) at the stop versus the published model, counting only degradations. We
tolerate at most 0.05 for both risks, and test each rule against this tolerance with a
one-sided bootstrap over stopped sessions. Supporting analyses report \emph{stop
precision}, the fraction of emitted stops that land on a converged iteration
($y_t = 1$), and \emph{session-level recall}: among sessions with at least one converged
iteration before publication, the fraction in which the rule stops on one.
\emph{Coverage} is the fraction of sessions in
which a rule stops. \emph{Savings} are expected per-session reductions over all evaluated
sessions (a session never stopped counts as zero), reported as a share of the
post-bootstrap human labels bought through active learning.

\section{Results}

\subsection{Effort Saved, Risk, and Cold-Start Exits}

\begin{table*}[t]
  \centering
  \small
  \begin{tabular}{lccccc}
    \toprule
    & \textbf{Cov.} & \textbf{Labels} & \textbf{Iters} & \textbf{FSR} & \textbf{DMR} \\
    \textbf{Method} & (\%) & \textbf{saved (\%)} & saved & (tol.\ 0.05) & (tol.\ 0.05) \\
    \midrule
    Business-pass only                & 100 & 92 & 6.9 & 0.092 ($p{=}1.00$) & 0.015 \\
    Stab.\ Predictions$^\dagger$      & 25  & 8  & 0.7 & 0.007 & 0.002 \\
    Pred.\ $\Delta$F$^\dagger$        & 16  & 5  & 0.4 & 0.000 & 0.002 \\
    Windowed rule ($w{=}3$)$^\dagger$ & 89  & 49 & 4.3 & 0.047 ($p{=}0.30$) & 0.011 \\
    Mean-entropy threshold            & 36  & 31 & 2.4 & 0.059 ($p{=}0.76$) & 0.009 \\
    \midrule
    \textbf{Proposed cascade}         & \textbf{88} & \textbf{66} & \textbf{4.6} & \textbf{0.040} ($p{=}0.047$) & \textbf{0.010} \\
    \quad Stage 1 only                & 50  & 38 & 1.9 & 0.004 & 0.005 \\
    \quad Stages 1+2                  & 80  & 60 & 3.4 & 0.013 & 0.007 \\
    \bottomrule
  \end{tabular}
  \caption{Main results on the temporal holdout (351 sessions). Savings are per-session
  means relative to the current $w{=}5$ publication point, as a share of
  post-bootstrap human labels. Each risk is tested against the 0.05 tolerance with a
  one-sided bootstrap test ($H_0$: risk $\ge 0.05$, $\alpha = 0.05$); FSR $p$-values are
  shown where $p \ge 0.001$, and DMR $p < 0.001$ for every rule. Among rules whose FSR is
  significantly below the tolerance, the cascade has the highest coverage and saves the
  most labels. $^\dagger$Cannot fire at iteration 0.}
  \label{tab:main}
\end{table*}

Table~\ref{tab:main} compares all rules on the temporal holdout.\footnote{All results were
recomputed for every rule in a single evaluation pass over the same 351-session holdout,
with one predictor and one labels-saved measure (the share of post-bootstrap human
labels). They supersede the submitted results, which combined two experiment runs and a
different labels-saved measure. The conclusions are unchanged.} The proposed cascade acts on 88\% of
sessions---on the other 12\% it never triggers, so they publish under the windowed rule
unchanged---and removes an expected 66\% of post-bootstrap human labels (95\% CI
62--70\%) and 4.6 iterations per session, while keeping both risks within the 0.05
tolerance: DMR 0.010 ($p < 0.001$) and FSR 0.040 (95\% CI 0.029--0.051; one-sided 95\%
upper bound below 0.05, $p = 0.047$). The full cascade clears the FSR tolerance narrowly;
the threshold and survival stages clear it decisively (FSR 0.013, $p < 0.001$) at 80\%
coverage and 60\% savings.

Among the baselines, \emph{business-pass only} covers all sessions at high risk (FSR
0.092): the business gate alone is not a stability signal. \emph{Stabilizing Predictions}
and \emph{Predicted Change of F} are safe but reach only 25\% and 16\% coverage and
cannot fire before iteration 3. The \emph{windowed rule} with $w{=}3$ covers 89\% but
saves fewer labels (49\%), its false-stop risk (0.047) is not significantly below the
tolerance ($p = 0.30$), and it cannot exit at iteration 0. The \emph{mean-entropy
threshold} covers 36\% and exceeds the tolerance (FSR 0.059): a low-entropy snapshot need
not mean the model has stopped changing. Of the 309 sessions the cascade stops, 78 (25\%;
22\% of all sessions) are stopped at iteration 0, before any human label is solicited.

\begin{table}[t]
  \centering
  \small
  \begin{tabular}{lcc}
    \toprule
    \textbf{Method} & \textbf{I0 Prec.} & \textbf{I0 Rec.} \\
    \midrule
    Business-pass only      & 0.61 & 1.00 \\
    Stab.\ Predictions      & --   & 0.00 \\
    Pred.\ $\Delta$F        & --   & 0.00 \\
    Windowed rule ($w{=}3$) & --   & 0.00 \\
    Mean-entropy threshold  & 0.85 & 0.42 \\
    \midrule
    \textbf{Proposed cascade} & \textbf{0.94} & \textbf{0.50} \\
    \bottomrule
  \end{tabular}
  \caption{Iteration-0 (cold-start) exits: precision and recall of stops made before any
  new human label, over the 145 sessions converged at iteration 0. Stabilizing
  Predictions, Predicted Change of F, and the windowed rule need a trailing window, so
  they cannot fire at iteration 0.}
  \label{tab:iter0}
\end{table}

Table~\ref{tab:iter0} isolates these cold-start exits, the highest-value and highest-risk
decisions. The cascade exits at 0.94 precision and stops half of the sessions truly
converged at iteration 0. This is most valuable when authoring a new classifier: an
iteration-0 exit publishes it on the bootstrapped model alone, without ever onboarding
annotators or running the labeling loop for that classifier. The savings do not come only
from these exits: excluding sessions stopped at $t = 0$, the cascade still saves an
expected 54\% of post-bootstrap human labels.

\subsection{Independent Validation via Human Audit}

\begin{figure}[t]
  \centering
  \includegraphics[width=0.8\columnwidth]{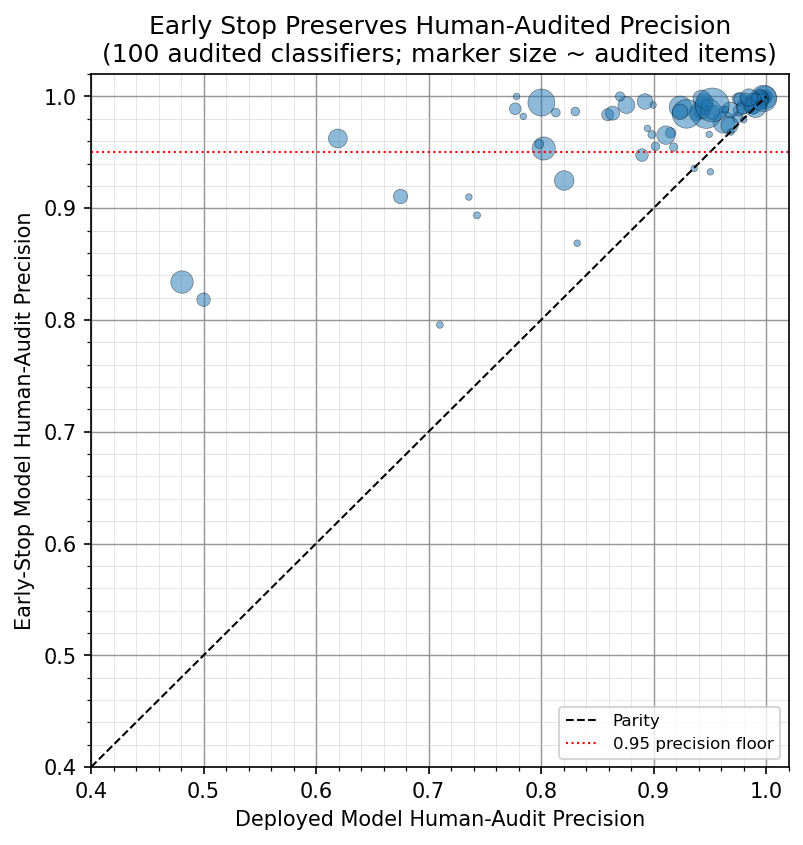}
  \caption{Human-audit precision on 100 classifiers: the \emph{Early-Stop} model (the
  proposed cascade's stop point, scored on the matched audited items in its corpus)
  versus the \emph{Deployed} model (published under the windowed rule, scored on its full
  audit sample). Points above the dashed parity line mean early stopping preserves or
  improves audited precision; the dotted line marks the 0.95 audit-pass floor.}
  \label{fig:audit}
\end{figure}

As a check independent of the pseudo-label, we use post-publication audits, in which
reviewers rate samples of a classifier's positive decisions. For 100 held-out audited
classifiers, selected to span both audit outcomes, we score the early-stopped model of the
deployed configuration on the audited items in its corpus (at least 50 per classifier)
and compare against the published model at its publish point (Figure~\ref{fig:audit}). The result
is non-inferiority: where the published model's audit passed, the early-stopped model also passes
(0.993 macro precision) while stopping a mean 3 iterations earlier;
where it failed, the early-stopped model is no worse (Figure~\ref{fig:audit}). Scored on this smaller matched sample, we claim non-inferiority rather than
superiority.

\subsection{Where the Windowed Rule Falls Short}

\begin{figure}[t]
  \centering
  \includegraphics[width=\columnwidth]{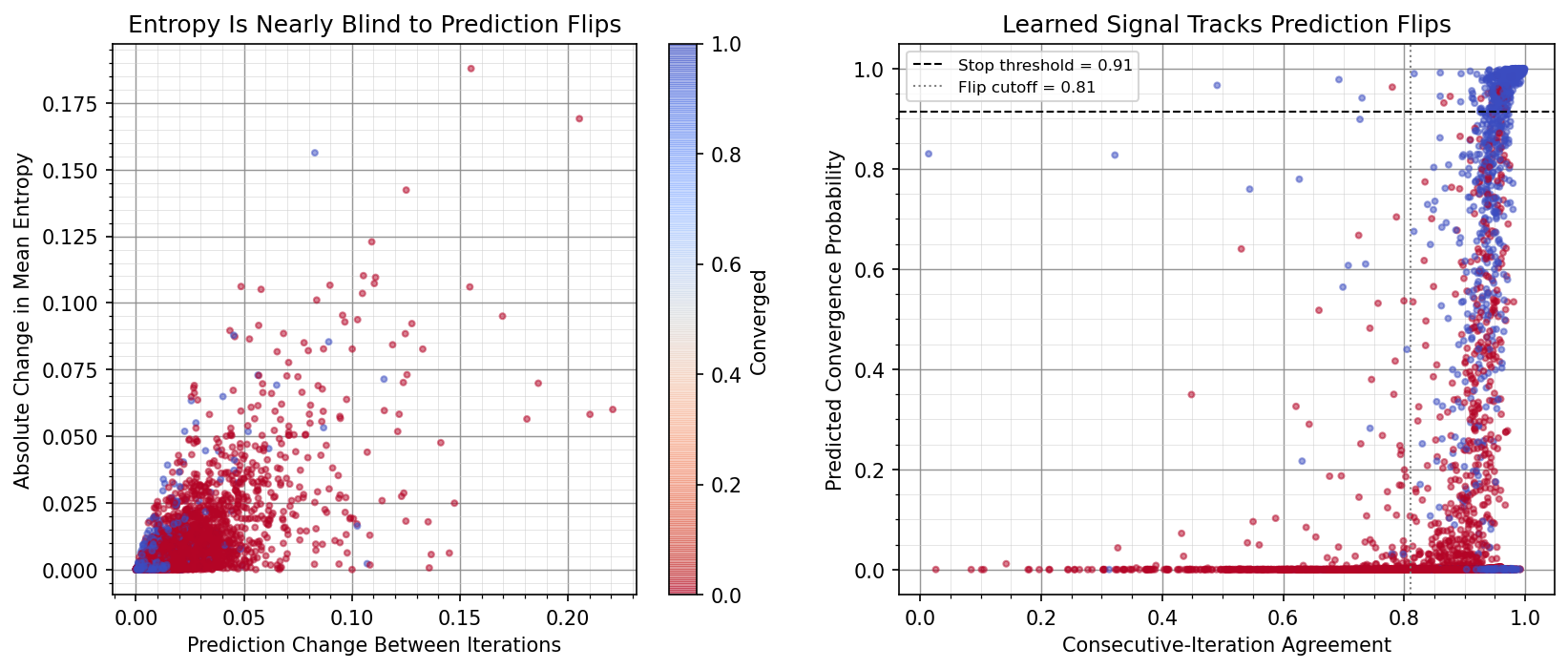}
  \caption{Flip blindness: entropy stays flat under large prediction swings (left), while
  the learned score tracks $\kprev$, the churn signal entropy ignores (right). Colored by
  true convergence.}
  \label{fig:flip}
\end{figure}

\begin{figure}[t]
  \centering
  \includegraphics[width=0.85\columnwidth]{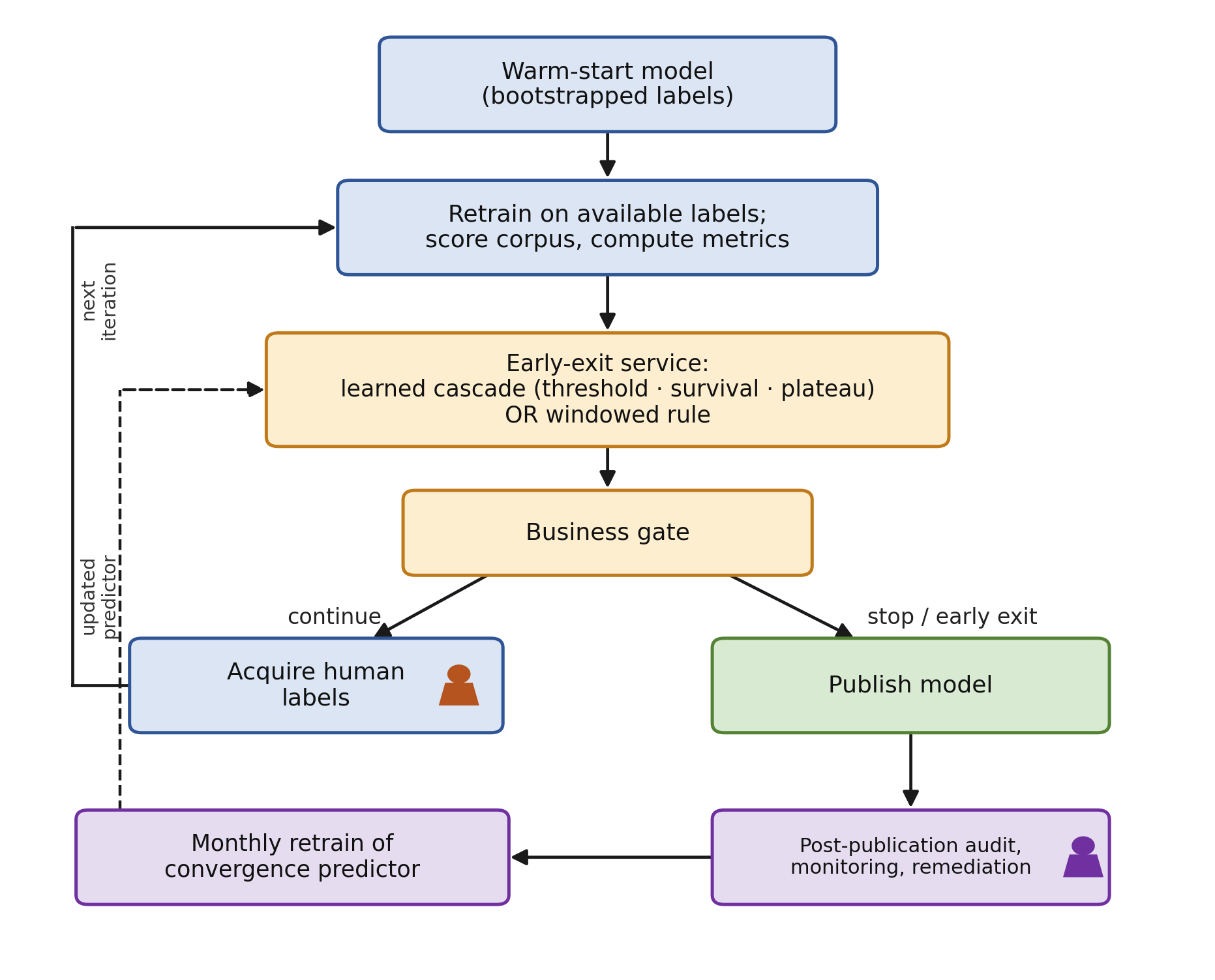}
  \caption{Deployed architecture. The early-exit service (learned cascade OR windowed
  rule) and the business gate decide stop/continue at each iteration. Human figures mark
  the annotator and auditor loops; audited sessions and the randomized holdout feed the
  monthly retrain of the predictor.}
  \label{fig:arch}
\end{figure}

\emph{Failure 1: entropy cannot see prediction flips.} A document that flips between
confident classes has near-zero entropy before and after, so the mean-entropy signal never
moves. The windowed rule's entropy check judges 5,510 holdout iterations stable
(including sessions whose business gate never passes), but only 16.8\% of them meet the
agreement bars of Eq.~(\ref{eq:label}). Worse, 644 of them, spread across 184 sessions,
are ``flip traps'': iterations with heavy churn ($\kprev < 0.81$) that the entropy check
still passes. The predictor's threshold stage fires on none of the 644
(95\% upper bound 0.6\%), reading the churn through $\kprev$ and the per-class agreement
features (Figure~\ref{fig:flip}); the full cascade's first stop lands on a flip trap in 12
of its 309 stops.

\emph{Failure 2: the windowed rule resets on noise.} One noisy iteration breaks the
flat-slope window and restarts the wait; the survival stage accumulates evidence
multiplicatively, so noise barely moves it. Under identical noise (Gaussian, 10\% of each
signal's IQR, 200 seeds, 321 sessions), the windowed stop shifts by 1.55 iterations and
moves in 89\% of sessions; the survival stop shifts by 0.001 in 1\%. The plateau fallback
is itself slope-based and shares this fragility.

\section{Deployment}

The cascade is deployed as an early-exit service (Figure~\ref{fig:arch}). At every
iteration it reads metrics the pipeline already logs and makes the stop/continue
decision, OR-ed with the retained windowed rule, so a session never stops later than
today. Before enabling it, we ran it as a shadow-mode pilot with an internal customer: the
cascade logged its stop decisions while the windowed rule kept control. It would have
stopped 44\% of the pilot classifiers at iteration 0, before any new human label, and all
of them passed post-publication human audit. We are now deploying the cascade incrementally in our classifier-authoring pipeline; across the more than 100 classifiers where it is active, it has reduced labeling effort by 79\%.

\paragraph{Safeguards.} Several layers of protection stand between a mistaken stop
decision and real harm. Every stop must first pass the business gate, so a session cannot
exit below the operational quality bar, and the early-exited model remains subject to the
same post-publication audits and remediation as before. The business gate also blocks
stops when quality degrades under distribution shift, and the predictor is retrained
monthly.

\paragraph{Retraining after full rollout.} Once early exit controls every session, the
published models that pseudo-labels reference become the cascade's own output; to keep
training labels independent, we plan to hold out a randomized 20\% of sessions each
quarter and run them to publication under the windowed rule. The holdout restores clean
full-length trajectories, from which pseudo-labels are regenerated, and detects drift in
the predictor's stop quality. It adds no new risk, since those sessions run exactly as
they did before early exit, and the predictor is never retrained on sessions it exited
early.

\section{Limitations and Practical Considerations}

\paragraph{What the hindsight label measures.} The pseudo-label is agreement with the
model that the windowed rule published, so it measures consistency with an audited
reference, not optimality: that model need not be the best the session could reach. The
reference is also conservative: the windowed rule publishes only after the business gate
passes and entropy has stayed flat for $W$ iterations, often several iterations after the
model has stabilized. A label defined by agreement with that model therefore errs toward
stopping late, leaving little room for premature exits. We therefore claim
non-inferiority to the windowed rule, checked by two measures independent of the label: DMR
on the business-gate metrics and the human audit. FSR (Eq.~\ref{eq:fsr}) reuses the
agreement bars of Eq.~(\ref{eq:label}) and is not independent. The stops are also robust
to the label definition: across three definitions and two training populations, the
threshold stage keeps 0.94--0.99 stop precision and a mean $\kappa$ of 0.95 at the stop
(Appendix~\ref{app:labels}).

\paragraph{Data requirements and new systems.} The predictor needs logged sessions with
known outcomes, but not many: in our cadence study (Appendix~\ref{app:cadence};
predictors trained on business-passing sessions), training on only 3 months of history
instead of 12 still gives held-out stop precision of 0.97 and average precision of
0.929, versus 0.947, and a six-month-old model loses little. A new system can start with
the windowed rule alone and enable the learned stages once sessions accumulate.

\paragraph{Feature engineering and maintenance.} Every feature is computed in one pass
from quantities the loop already logs (corpus scores and decision thresholds at the
current and previous iteration, label counts, and the logged confusion matrix), without
access to the documents, so the same code applies to any classifier that rescores a fixed
corpus, in any modality. Feature selection keeps 52 of the 60 candidate features
(Appendix~\ref{app:rfecv}), and one predictor serves the whole fleet: it is retrained
monthly and costs one LightGBM call per iteration. Porting the framework to a new system
means logging per-iteration corpus scores and label counts, regenerating pseudo-labels,
and retraining; $\tau$, $\alpha$, and the fallback window can be re-tuned without
retraining.

\section{Conclusion}

We presented a supervised framework for early exit in active learning that replaces fixed
windowed stability heuristics with a learned convergence predictor. The three-stage
cascade cuts an expected 66\% of post-bootstrap human labels per session while keeping
false-stop and downstream risk within the 0.05 tolerance, and uniquely enables cold-start
exits: at 0.94 precision it stops, before any human label, half of the sessions already
converged at the outset, and these account for 25\% of its stops. In an incremental deployment covering more than 100 classifiers, it has cut labeling effort by 79\%. The key insight is that convergence is \emph{predictable}: the
model a loop eventually ships labels the stopping decision in hindsight, which turns it
into ordinary supervised prediction. Developed for product classification, the approach applies to any
active-learning setting with (i) iterative human-in-the-loop retraining, (ii) historical
sessions with known outcomes, and (iii) non-trivial over-labeling cost, such as content
moderation, medical coding, or legal document review.

\bibliography{references}

\appendix
\setcounter{secnumdepth}{2}

\section{Technical Appendix}

This appendix collects supporting detail deferred from the main paper: the feature list,
feature selection, model and hyperparameter ablations, label-definition robustness, and
retraining cadence.

\subsection{Feature Details}
\label{app:features}

The predictor starts from 60 candidate features in seven groups. \emph{Scores} are the
model's per-document match probabilities over the scored corpus; \emph{decisions} are the
match, no-match, or abstain labels the pipeline assigns from these scores.

\paragraph{Group 1: Agreement with the previous iteration (8).} Cohen's kappa
(Eq.~\ref{eq:kappa}) between the current and previous iteration's decisions ($\kprev$),
with its observed-agreement and chance-agreement terms; the share of documents that keep
a no-match, match, or abstain decision; and the number of consecutive iterations over
which $\kprev$ has risen or fallen.

\paragraph{Group 2: Prediction distribution (9).} The mean, median, standard deviation,
minimum, and maximum of the scores; the share of documents with each decision; and
the non-abstain share.

\paragraph{Group 3: Entropy quantiles (19).} The 5th to 95th percentiles, in steps of 5,
of the document-level binary entropy of the scores.

\paragraph{Group 4: Threshold margins (7).} The lower and upper decision thresholds and
the gap between them; the mean distance of the scores to each threshold; and the share of
documents within 0.05 of each threshold, the documents closest to flipping.

\paragraph{Group 5: Confusion-matrix fractions (6).} The cells of the confusion matrix of
the model's predictions (match, no-match, abstain) against the human labels (match,
no-match), each divided by the total.

\paragraph{Group 6: Label counts and progress (4).} The match, no-match, and total label
counts, each divided by the corpus size, and the iteration index.

\paragraph{Group 7: Interaction terms (6).} The pairwise products of the match share, the
abstain share, the non-abstain share, and the iteration index.

Alongside these groups, the predictor also receives the business-gate status at the
current iteration.

\subsection{Feature Ablation (RFECV)}
\label{app:rfecv}

\begin{figure*}[t]
  \centering
  \includegraphics[width=0.7\textwidth]{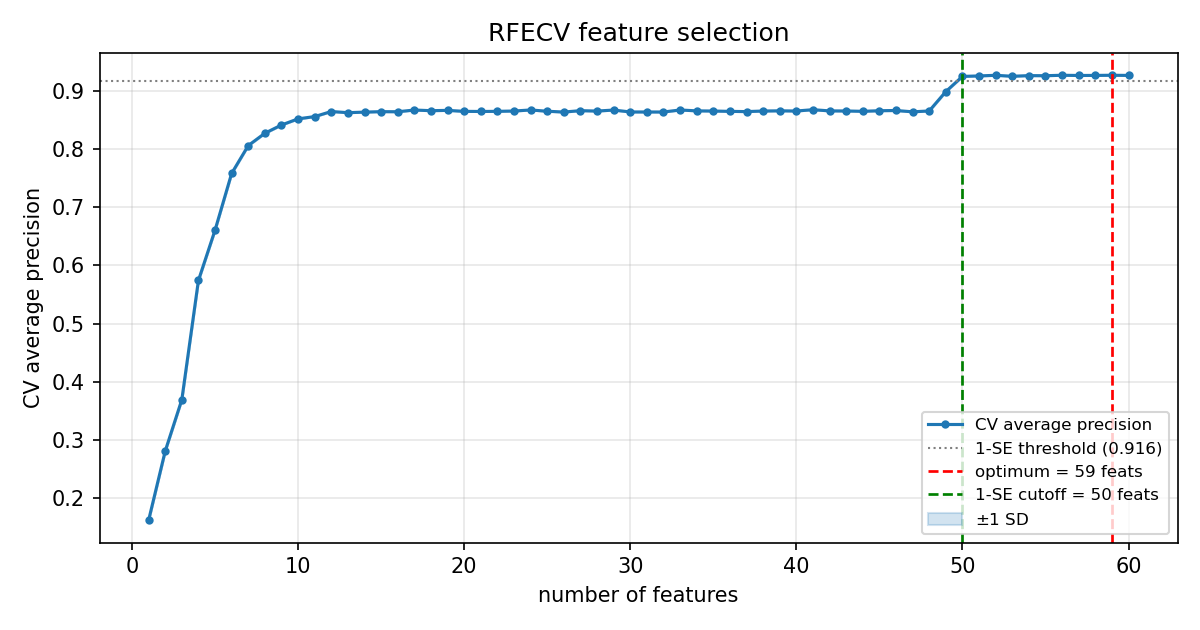}
  \caption{RFECV cross-validated average precision versus number of features, with the
  optimum (red dashed) and the 1-standard-error threshold (grey). Subsets on the top
  plateau, above the threshold, are within one standard error of the optimum.}
  \label{fig:rfecv}
\end{figure*}

\begin{figure*}[t]
  \centering
  \includegraphics[width=0.62\textwidth]{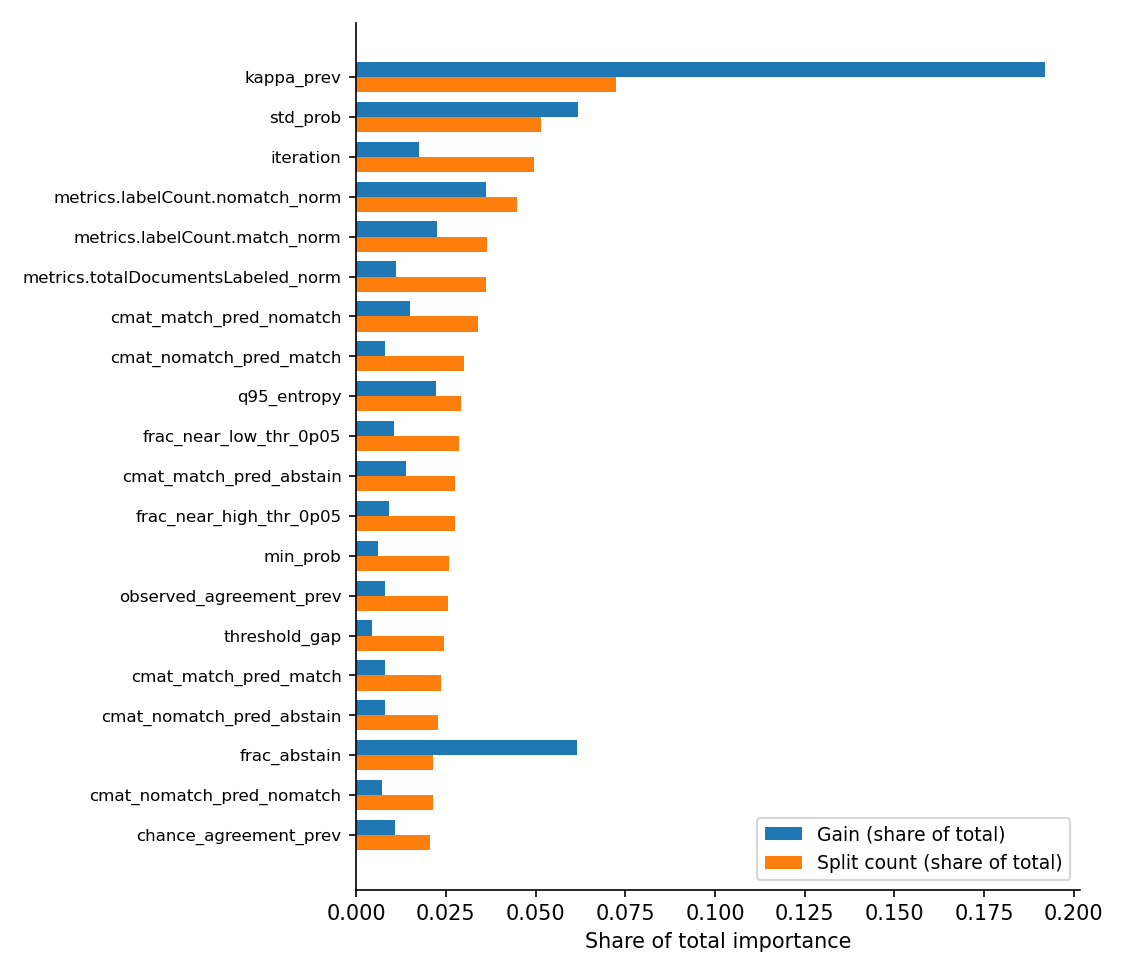}
  \caption{LightGBM feature importance, gain (blue) and split count (orange) overlaid,
  each as a share of its total; top 20 of 52 features by split count, deployed
  configuration. The business gate (33\% of gain from 1\% of splits) falls outside this
  ranking: one decisive split, high in the trees.}
  \label{fig:importance}
\end{figure*}

Recursive feature elimination with cross-validation (RFECV) over the 60 candidate features
shows cross-validated average precision rising in two steps to a top plateau
(Figure~\ref{fig:rfecv}). The 1-standard-error rule accepts any subset of 50 or more
features on this plateau; we keep the 52 features that RFECV retains under all six label
and training-population variants of Appendix~\ref{app:labels}, at negligible cost (0.924
versus 0.928 at the optimum). The retained features span every engineered group,
indicating that no single group dominates and the signal is genuinely multivariate.
Figure~\ref{fig:importance} overlays the gain and split importances of the deployed
LightGBM, ranked by split count, and the two views disagree in an informative way. By gain
the business flag dominates (33\% of total loss reduction) yet accounts for only 1\% of
splits, too few to enter the split-ranked top 20: it is a binary gate used once, high in
the trees, that cheaply rules out pre-quality iterations. Consecutive-iteration agreement
$\kprev$ tops the split ranking (7\% of splits) with the second-largest gain share (19\%),
making it the workhorse stability signal. The remaining split budget spreads across
iteration, probability dispersion, normalized label counts, confusion-matrix fractions,
and the entropy quantiles: many low-gain splits that refine the boundary rather than
define it.

\subsection{Model and Hyperparameter Ablation}
\label{app:models}

\paragraph{Training loss.} The predictor of Eq.~(\ref{eq:pred}) is trained with weighted
binary cross-entropy,
\begin{equation*}
  \mathcal{L} = -\frac{1}{N} \sum_i w_i \left[ \beta\, y_i \log p_i
  + (1 - y_i) \log(1 - p_i) \right],
\end{equation*}
where $\beta$ is the negative-to-positive class ratio and
$w_i = 1 + \max_{\text{session}} \kappa$ upweights sessions whose best iteration reaches
high agreement with the published model. \emph{Calibration note:} consecutive iterations
are correlated, so the survival score $S(t)$ of Eq.~(\ref{eq:surv}) is an operational
evidence-accumulation score rather than a calibrated survival probability; tuning $\alpha$
on validation absorbs this approximation.

\begin{figure*}[t]
  \centering
  \includegraphics[width=\textwidth]{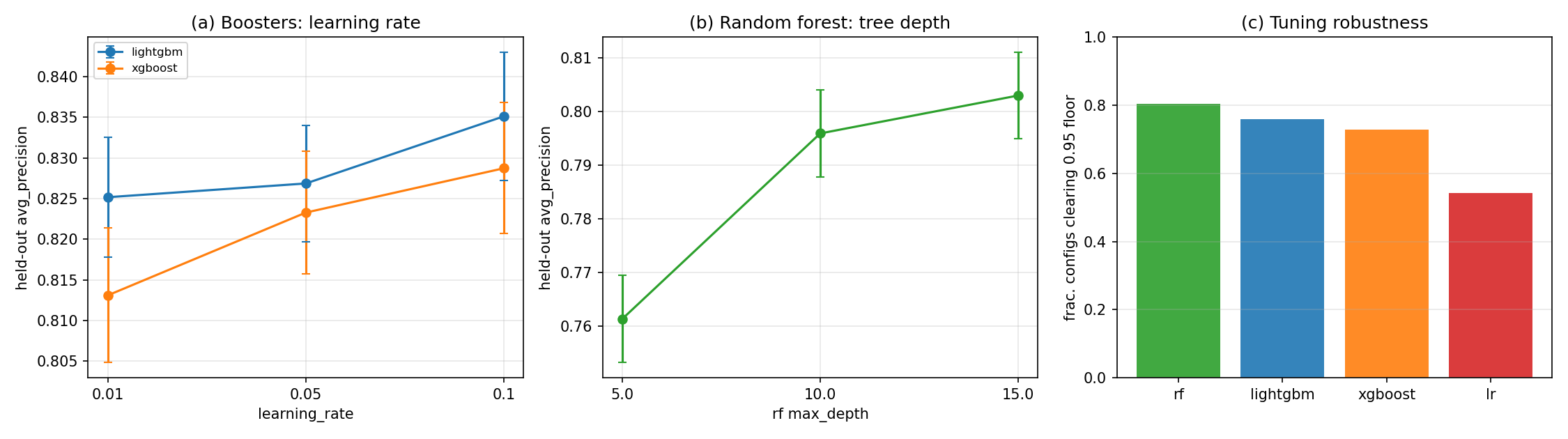}
  \caption{Held-out hyperparameter ablation (floor-clearing configurations). (a) Average
  precision rises mildly with learning rate for both boosters. (b) Random-forest average
  precision rises with tree depth. (c) Fraction of grid configurations clearing the 0.95
  stop-precision floor. Points in (a) and (b) are means over the floor-clearing
  configurations at each setting, not the best configuration quoted in the text.}
  \label{fig:hparam}
\end{figure*}

In a separate hyperparameter study, we sweep the full grid of four classifier families,
LightGBM, XGBoost \citep{chen2016xgboost}, random forest, and $L_1$/$L_2$ logistic
regression. Each configuration is fit on the training pool, has its threshold tuned to the
0.95 stop-precision floor on a session-grouped validation split of that pool, and is then
scored once on the holdout. The gradient-boosted trees are the strongest and
essentially tied: the best LightGBM and XGBoost configurations both reach 0.947 held-out
average precision at 0.97 stop precision, ahead of random forest (0.928) and logistic
regression (0.896). Within the floor-clearing configurations, held-out average precision
varies little across the grid, improving mildly with learning rate and, for the random
forest, with tree depth (Figure~\ref{fig:hparam}). The fraction of grid configurations
that clear the 0.95 floor is 80\% for random forest, 76\% for LightGBM, and 73\% for
XGBoost, but only 54\% for logistic regression, so the tree models tolerate a wide range of
settings. The headline predictor's hyperparameters are selected by grouped
cross-validation on the training pool, not from this sweep, which is reported for
transparency; cross-validation also selects LightGBM.

We also considered sequence models (e.g., a small recurrent network) over the raw
per-iteration metric trajectories. Gradient-boosted trees over engineered features were
preferred: the training set is thousands of sessions, not millions; the trajectory
information a sequence model would have to discover is already captured by the engineered
features; missing metrics are handled natively; the predicted probabilities are well
calibrated, as the survival stage requires; and the operating parameters remain
interpretable thresholds.

\subsection{Robustness to the Pseudo-Label Definition}
\label{app:labels}

Table~\ref{tab:labels} retrains the predictor under three label definitions and two
training populations and reports the threshold stage on the same holdout. \emph{With
business gate} is Eq.~(\ref{eq:label}); \emph{agreement only} drops the business-gate
condition; \emph{stable tail} labels the flat tail of each session's $\kappa_t$
trajectory, located with a second-difference knee detector \citep{satopaa2011kneedle}, so
every session receives at least one positive label. Stop precision and recall are
measured against each definition's own label; mean $\kappa$ at the stop measures the
stops against the published model and is comparable across rows. Every configuration
stops at $\kappa \approx 0.95$; the definitions differ mainly in reach.

\begin{table*}[t]
  \centering
  \small
  \begin{tabular}{llccccc}
    \toprule
    \textbf{Label} & \textbf{Training population} & \textbf{Prec.} & \textbf{Cov.} &
    \textbf{Recall} & \textbf{I0 Rec.} & \textbf{$\kappa$ at stop} \\
    \midrule
    \textbf{With business gate} & \textbf{all sessions} & \textbf{0.97} & \textbf{0.50} & \textbf{0.54} & \textbf{0.35} & \textbf{0.95} \\
    With business gate & business-passing      & 0.96 & 0.54 & 0.58 & 0.46 & 0.95 \\
    Agreement only     & all sessions          & 0.96 & 0.37 & 0.36 & 0.41 & 0.95 \\
    Agreement only     & business-passing      & 0.94 & 0.30 & 0.30 & 0.31 & 0.95 \\
    Stable tail        & all sessions          & 0.99 & 0.46 & 0.40 & 0.25 & 0.95 \\
    Stable tail        & business-passing      & 0.98 & 0.62 & 0.50 & 0.35 & 0.95 \\
    \bottomrule
  \end{tabular}
  \caption{Threshold stage under alternative pseudo-label definitions and training
  populations (holdout of 351 sessions; same training run as Table~\ref{tab:main}).
  \emph{Cov.}: share of the 351 sessions in which the stage stops. Headline configuration
  in bold.}
  \label{tab:labels}
\end{table*}

\begin{figure*}[t]
  \centering
  \includegraphics[width=\textwidth]{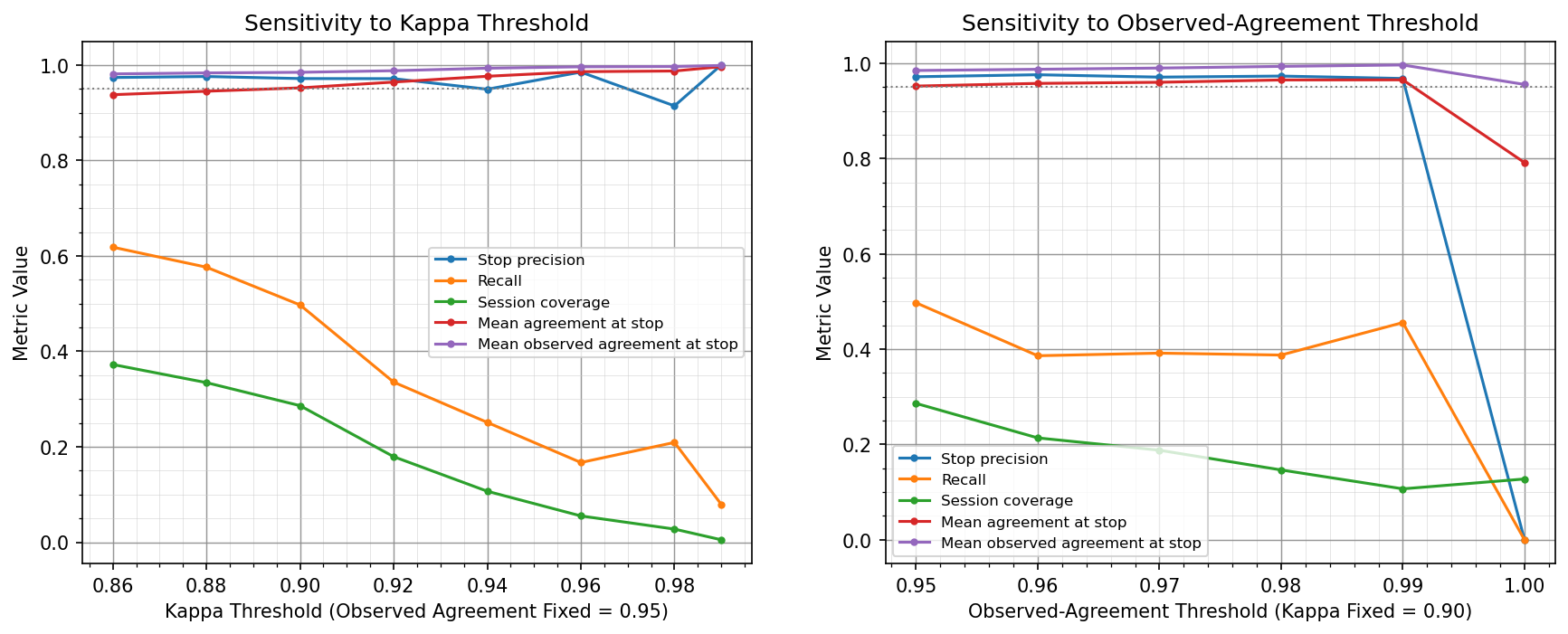}
  \caption{Held-out metrics as the kappa threshold (left) and observed-agreement threshold
  (right) vary, with the other fixed. ``Mean agreement at stop'' is the mean $\kappa$ at
  the stop; session coverage is a share of all holdout sessions.}
  \label{fig:sens}
\end{figure*}

\paragraph{Agreement thresholds.} Because labels regenerate from cached metrics, the
thresholds in Eq.~(\ref{eq:label}) are an operating knob. Retraining a predictor on
business-passing sessions while sweeping the kappa threshold from 0.86 to 0.99 (observed
agreement fixed at 0.95), stop precision stays between 0.91 and 1.00 while recall falls
from 0.62 to 0.08 and session coverage (as a share of all holdout sessions) from 0.37
to 0.005, as mean kappa at the stop rises from 0.94 to 1.00 (Figure~\ref{fig:sens}).
Sweeping observed agreement from 0.95 to 0.99 (kappa fixed at 0.90) behaves similarly;
1.00 is degenerate, since essentially no iteration reaches perfect corpus-wide agreement.
Stricter thresholds trade coverage for a more conservative stop, and the adopted
0.90/0.95 setting is a balanced midpoint.

\subsection{Retraining Cadence and Staleness}
\label{app:cadence}

\begin{figure*}[t]
  \centering
  \includegraphics[width=0.62\textwidth]{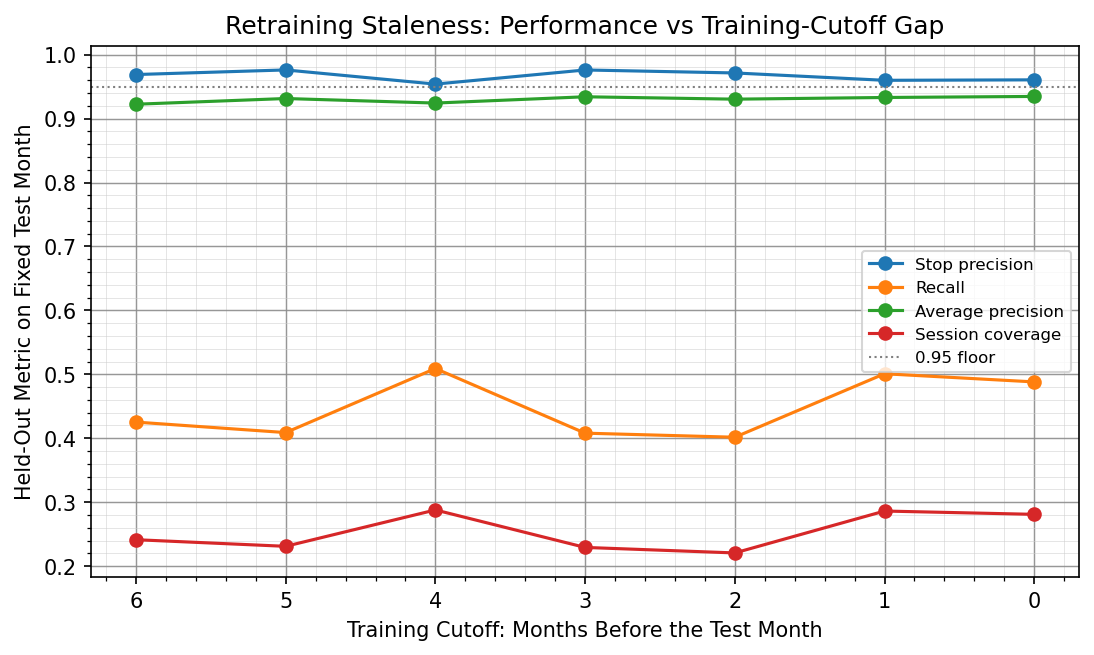}
  \caption{Held-out performance on the fixed holdout as the training cutoff slides back
  0--6 months (five-month training window of business-passing sessions; session coverage
  is a share of all holdout sessions).}
  \label{fig:cadence}
\end{figure*}

For predictors trained on business-passing sessions, training on the most recent 3, 6, 9,
or 12 months of history (evaluated on the fixed holdout) leaves held-out stop
precision between 0.96 and 0.97 and average precision between 0.929 and 0.947; a predictor
trained on only the most recent 3 months does nearly as well as one trained on 12. To probe staleness, we
fix the holdout and slide the training cutoff back 0--6 months while holding the
training window at five months: stop precision stays between 0.95 and 0.98 and average
precision drifts only from 0.935 to 0.922 (Figure~\ref{fig:cadence}). Performance decays
slowly with model age, so the monthly cadence we adopt comfortably maintains the precision
floor. The staleness horizon is limited to six months by the length of available history.

\end{document}